\pdfoutput=1
\documentclass{article} %

\usepackage{iclr2027_conference,times}

\usepackage[utf8]{inputenc} %
\usepackage[T1]{fontenc}    %
\usepackage[colorlinks=true]{hyperref}
\usepackage{xcolor}
\definecolor{linkblue}{RGB}{29,21,165}
\hypersetup{linkcolor=linkblue,citecolor=linkblue,urlcolor=linkblue}       %
\usepackage{url}            %
\usepackage{booktabs}       %
\usepackage{amsfonts}       %
\usepackage{nicefrac}       %
\usepackage{microtype}      %
\usepackage{xcolor}         %
\usepackage{xspace}

\usepackage{amsmath}
\usepackage{cleveref}
\usepackage{graphicx}
\usepackage{subcaption}
\usepackage{multirow}
\usepackage{longtable}
\usepackage{float}          %
\usepackage{tikz}
\usepackage{tabularx}
\usepackage{pgfplots}
\pgfplotsset{compat=1.18}
\usepackage{pgf-pie}
\usepackage{arydshln}
\makeatletter\expandafter\let\csname endtabular*\endcsname\endtabular\makeatother
\usepackage[most]{tcolorbox}
\usepackage{listings}
\usepackage{pifont}

\usepackage{amsmath,amssymb,amsthm,bbm}

\usepackage{graphicx}
\usepackage{xcolor}
\usepackage{tikz}

\usetikzlibrary{positioning, arrows.meta, shapes.geometric, calc, shadows, fit, backgrounds, shapes, shapes.symbols,patterns}

\definecolor{bluep}{rgb}{0.0, 0.22, 0.66}
\definecolor{redp}{rgb}{0.93, 0.11, 0.14}

\tcbuselibrary{raster, skins}

\usepackage{multirow}
\usepackage{tabularx}
\usepackage{array}
\usepackage{makecell}

\usepackage[normalem]{ulem}
\usepackage{comment}

\usepackage{tabularray}

\newcommand{\projectname}[0]{\textsc{FullStackArena}\xspace}

\title{\projectname: Evaluating Browser Agents in Dynamic and Temporally Evolving Full-Stack Environments}

\author{%
  \small\bfseries \makebox[\textwidth][s]{Jiaheng Lu$^{1}$\thanks{Correspondence to: \texttt{jiaheng@engineering.upenn.edu}}, Xian Wang$^{1}$, Chuyue Wang$^{1}$, Shrishti Roy$^{1}$, Colin Zhao$^{1}$, Sidharth Sankhe$^{1}$, Xuting Liu$^{1}$,}\\
  \small\bfseries Spyros Pavlatos$^{1}$, Linh Phan$^{1}$, Vincent Liu$^{1,2}$ \\[4pt]
  \small\mdseries $^{1}$University of Pennsylvania \quad $^{2}$NVIDIA%
}

\iclrfinalcopy %

\begin{document}

{\setlength{\tabcolsep}{0pt}\maketitle}
\lhead{Preprint}

\begin{abstract}
Existing browser-use benchmarks largely assume a classical, static web architecture.
In contrast, today's web relies heavily on dynamic, stateful, and temporal behaviors driven by asynchronous requests, persistent server communications, and real-time user interactions.
Consequently, current agents struggle to handle the non-deterministic, partially observable nature of modern web applications.
This exposes fundamental flaws not just in the models themselves, but in current agent architectures and prompting strategies.
To address these deficiencies, we introduce \projectname, a novel browser-use benchmark that challenges web agents with complex, full-stack environments.
\projectname encompasses six diverse, fully operational websites spanning online bidding, stock trading, ride-hailing, maps, social media, and video. While emulating the dynamic impact of time-sensitive events, the benchmark remains entirely self-hosted, deterministic, and reproducible. Across all 781 tasks, the four baseline models pass only 16--18\% of attempts on average across our evaluation settings.

\end{abstract}

\section{Introduction}
\label{sec:intro}

The web is the primary front-end into much of our daily lives:
we use it to find restaurants, to get to those restaurants, to connect to and ask friends to join us, and to trade stocks to fund all of these endeavors.
To enable automated interaction with this infrastructure, researchers have integrated Large Language Models (LLM) into agentic browser workflows like OpenAI's Atlas~\citep{atlas-openai}, Perplexity's Comet~\citep{comet-perplexity}, and Google's Gemini-integrated Chrome~\citep{gemini-chrome-auto-browse}.

Alongside those autonomous agents, researchers have developed a slew of benchmarks to understand and evaluate their capabilities~\citep{mind2web, worldofbits, webarena, visualwebarena, videowebarena,webshop}.
Today's benchmarks capture a wide range of website formats and tasks, from testing common website user interface elements~\citep{worldofbits} to tasks that require visual information and multimodality~\citep{visualwebarena,videowebarena}.
While some of these benchmarks involve releasing agents onto the real Internet~\citep{mind2web}, for practical reasons (e.g., the need for reproducibility, verifiable task solutions, and avoidance of CAPTCHAs), self-hosted benchmarks, typically comprising a handful of websites and associated tasks packaged in a Docker image, remain an important staple of modern browser-use evaluation.

Unfortunately, while today's benchmarks are thorough and diverse in their application domains and tasks, they tend to assume a classical, request-response model of the web.
The client browser sends HTTP requests to a server to fetch static HTML, CSS, and JavaScript content (often in a RESTful style), they get a response back, the browser parses/renders it locally, and the agent executes an action in response.

The modern web is substantially more complex.
Today's web servers no longer serve solely static content; they are now general-purpose programs that exhibit dynamic, stateful, and time-dependent behavior.
Likewise, communication between the browser and server is no longer limited to one-off GET and POST HTTP requests; it can also occur via asynchronous HTTP requests (e.g., \texttt{XMLHttpRequest} and \texttt{fetch}) and through persistent communication channels like WebSockets. 
Through these mechanisms, the content and behavior of modern websites are not just a function of individual users' actions, but also of external events, other users, and backend updates.

TikTok offers a concrete example of this complexity.
A user visiting \texttt{tiktok.com} will issue a series of HTTP requests to fetch the main page and all of the content necessary to render the first video and at least four subsequent videos---as the user scrolls, the website's JavaScript will issue asynchronous prefetches of new videos using \texttt{XMLHttpRequest} and \texttt{fetch} operations.
TikTok's web servers, in addition to serving the above requests, collect statistics on all user interactions (even mouse clicks on `empty' areas of the web page) and measure dwell time on all videos.
If a user shows interest in a topic, their recommendation embedding will update within 1 minute~\citep{liu2022monolithrealtimerecommendation}.
In essence, \emph{when} an action is taken—and \emph{how long} a user remains on a page—can directly influence future actions.

Existing browser-use agents can struggle to handle dynamic, time-dependent, and partially observable behavior.
The problem is exacerbated by the common practice of stripping JavaScript and CSS---which comprise the overwhelming majority of website size---out of the model inputs.
In most cases, the agents are unaware of the rich set of interactions that are taking place in the background.
Thus, the issues with existing agents are not limited to the models themselves, but \textit{the underlying architecture of the agents and how/when we prompt them}.

To quantify these deficiencies and facilitate the development of autonomous web agents, we present \projectname, a novel benchmark suite for browser agents.
\projectname provides evaluations over complex web services with asynchronous state changes and temporal dependencies, in addition to the traditional request-response workloads assumed by today's agents.
While emulating these complexities, it simultaneously guarantees reproducibility and determinism through a combination of pseudo-randomness and procedural generation.
\projectname's applications are realistic and broad, encompassing six fully operational applications, each representing a distinct domain prevalent on the Internet: online bidding, stock trading, street maps, ride-hailing, a social media and video platform enhanced with recommendation systems.

Experiment results show that existing browser agents perform relatively poorly on our benchmark, with an end-to-end task success rate of 10.5--24.1\%.
We attribute the limited performance of current LLMs to their inability to actively explore and recover from failures when they try to complete complex tasks.
These outcomes underscore the necessity for further development towards robust and effective agents in \projectname.

\section{The Modern Web}

We begin with a primer on the structure and most relevant components of the modern web, before providing an overview of how existing browser agents interact with it.

\begin{figure}[t]
    \centering
    \includegraphics[
        width=0.87\linewidth
    ]{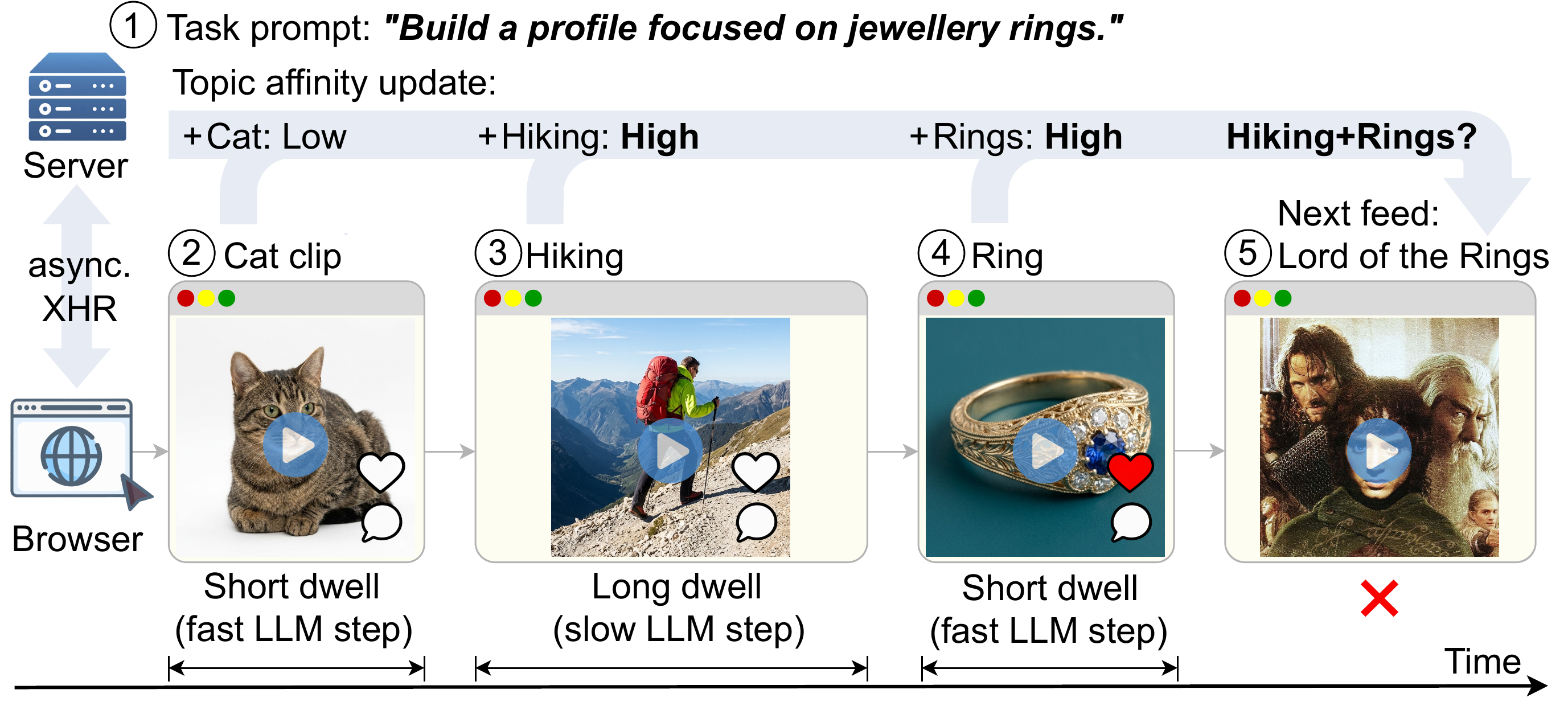}
\caption{
A browser agent interacting with a dynamic short-form video platform.
Step 1 gives the task; Steps 2--4 show the server asynchronously updating topic
affinity: a long hiking dwell
(e.g., from a slow LLM step) raises \emph{Hiking}, while liking the ring raises
\emph{Rings}.
In Step 5, these combined signals lead to \emph{The Lord of the Rings} rather
than ring-focused content, so the task fails.
}
    \label{fig:tiktok}
\end{figure}

\subsection{Clients: The DOM and JavaScript}

A webpage begins as an HTML document: a tree of nested tags that references further resources (CSS, images, JavaScript libraries) which the browser fetches while parsing.
In the Web~1.0 model, that document \emph{was} the page; it was rendered once and did not change until the user navigated away.

Modern pages are instead running programs.
The browser parses the HTML into the Document Object Model (DOM), a live, in-memory tree of element, attribute, and text nodes that represents what the user can currently see.
Embedded JavaScript, triggered by user input (e.g., \texttt{onclick}), browser events (e.g., page load), timers, or arriving network data, can add, remove, or modify DOM nodes at any point after the initial load.
The HTML a server returns is therefore only the page's \emph{starting} state; what an agent observes depends on which scripts have run, and when.

These mechanisms, together, allow web developers to control the content displayed in the browser.

\subsection{Servers and Client-server Interaction}

Servers have evolved in parallel.
Although HTTP itself is stateless, modern backends (e.g., \texttt{node.js}) keep per-session state in cookies, caches, and databases, and their logic is increasingly time-aware: rate limits, session timeouts, expiring tokens, and time-varying prices make a response depend on \emph{when} a request arrives, not just on what it contains.

The browser, in turn, no longer has to reload the page to communicate with the server.
With \texttt{XMLHttpRequest} (XHR) and its Promise-based successor, the Fetch API, JavaScript issues asynchronous requests in the background and patches the DOM when responses arrive.
Infinite scroll is the canonical example (\Cref{fig:tiktok}): while the user watches, the client prefetches the next several videos (5+ on TikTok) and the server's recommender decides what to serve, so the page never reloads but its content keeps changing.
WebSockets extend XHR and Fetch with a persistent, full-duplex channel over which the server can \emph{push} updates at any moment, and Server-Sent Events (SSE) provide a lighter one-way stream for notifications and live feeds.
Newer protocols extend this even further, e.g., WebTransport~\citep{webtransport} over QUIC and peer-to-peer WebRTC~\citep{webrtc}.
The browser is, thus, only the surface of a deep, stateful, time-dependent stack: page content changes in response to the server, other users, and the clock, not only to the user's own actions.

\subsection{The Gap in Today's AI Browser Benchmarks and Agents}

The current paradigm of browser automation largely assumes the more traditional, request-response model of the web.
While existing benchmarks have enabled tremendous strides in the capability of browser automation, particularly in terms of visual reasoning~\citep{visualwebarena,videowebarena,worldofbits} and task-specific accuracy~\citep{drouin2024workarena,webshop,lu2024weblinx,yoran2024assistantbench,wei2025browsecomp}, they predominantly operate under the assumption of a quasi-static environment where state transitions are triggered exclusively by agent actions, and ignore the fact that the modern web is a dynamic system where the outputs are often a function of time as much as a function of request content.

State-of-the-art agents, such as WebVoyager~\citep{he2024webvoyager}, the \texttt{browser-use} library~\citep{browseruse2026}, and commercial solutions (e.g., Perplexity's Comet, OpenAI Atlas, and Google Chrome Auto Browser), largely inherit this assumption:
each step first observes the DOM or a visual screenshot, predicts an action (e.g., a click or keystroke), and captures the resulting change in state. 

The extent of temporal awareness in contemporary agents is generally limited to a primitive \texttt{wait} action.
This mechanism is primarily utilized as a heuristic to ensure page resources have finished loading or to bypass simple UI transitions.
These waits are typically hard-coded (e.g., 5\,s) or bounded by a small maximum duration, intended to serve more as a `pause' button than a strategic tool.

As a concrete example of the impact of a simplistic model of web interaction, consider \Cref{fig:tiktok}, where the agent is instructed to build a ring-focused profile to more efficiently research rings.
The lack of precise control over decoding and dwell time can cause the server's recommendation system to overestimate the user's interest in other topics (e.g., hiking and, by extension, Lord of the Rings), leading it to serve a different feed than the user intended.
More generally, on modern platforms, delayed action or repeated attempts can lead to missing windows for critical interactions (e.g., stock trading interfaces, flash sales, or multi-factor authentication loops).
Because these agents lack a model of temporal state, they cannot distinguish between a server that is busy and a server that has permanently transitioned to a new state due to a timeout.

Crucially, this gap is due to more than just limitations in the models' reasoning capabilities or context windows---the underlying architecture of today's browser agents is ill-suited to the complexities of the modern web.

\section{\projectname: Toward a Richer Browser Agent Environment}
\label{sec:solution}

\begin{figure}[t]
    \centering
    \begin{minipage}[t]{0.48\linewidth}
        \centering
        \includegraphics[width=\linewidth]{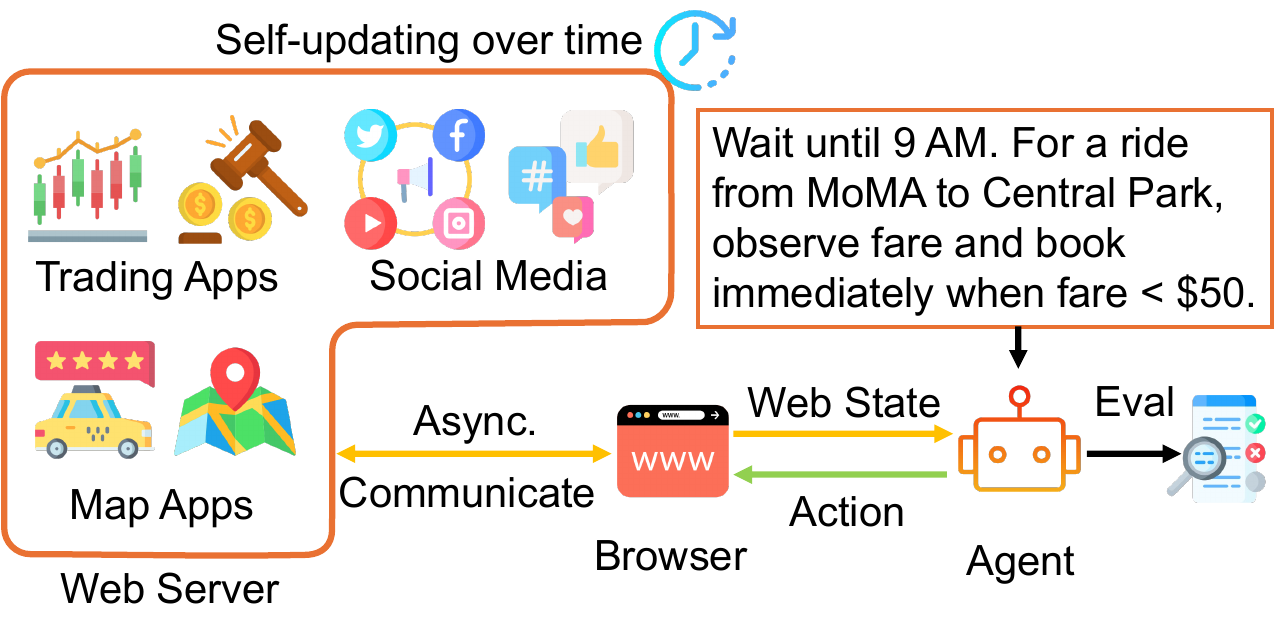}
    \end{minipage}
    \hfill
    \begin{minipage}[t]{0.48\linewidth}
        \centering
        \includegraphics[
            width=\linewidth,
        ]{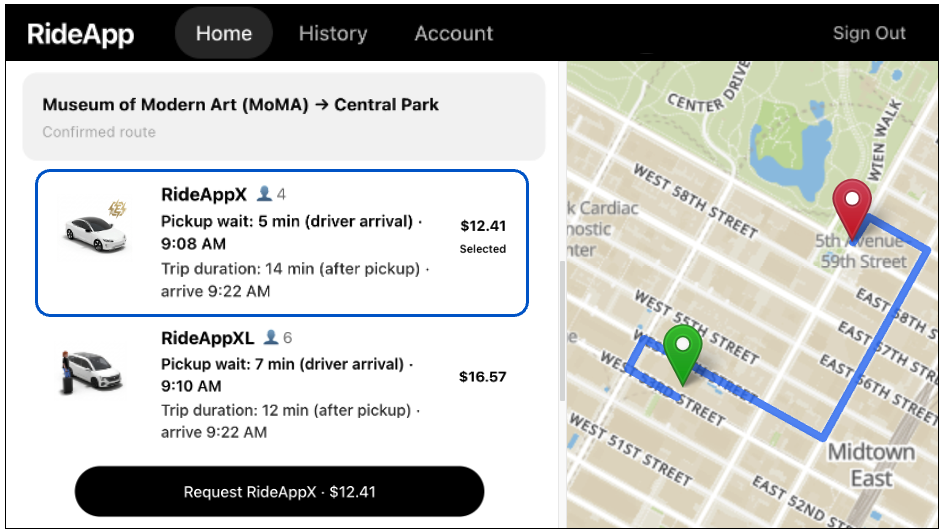}
    \end{minipage}
\caption{
Left: Overview of \projectname{}, where browser agents interact with
self-updating web servers through asynchronous communication.
Right: Screenshot of RideApp, one of the six websites. Its
backend asynchronously updates time-varying information such as ETA and fare.
}
    \label{fig:overview}
\end{figure}

This paper presents \projectname, a benchmark suite for evaluating browser agents on dynamic, asynchronous, and time-dependent web environments.
Like popular existing benchmarks~\citep{webarena,visualwebarena,videowebarena,drouin2024workarena,worldofbits}, \projectname is a standalone environment that provides realistic, reproducible, and deterministic tasks, along with evaluation tests and captured trajectories. We select auction, stock trading, video, social media, mapping, and ride-hailing websites due to their prevalence in everyday life.
The overall architecture of \projectname (see \Cref{fig:overview}) also mirrors existing benchmark suites, with the major addition being the inclusion of complex, asynchronous server-side updates and communication. This shift, while seemingly small, introduces several important challenges and implications for \projectname's design, modeling, and task/evaluation construction, detailed below.

\subsection{Ensuring Reproducibility via Procedural Determinism}
\label{sec:determinism}

To ensure consistent benchmarking and fair longitudinal comparisons, the environment must remain stable across repeated evaluations.
This goal stands in direct conflict with the non-determinism
and time-sensitivity we seek to emulate from the modern web---in a `full stack' environment, reproducibility must extend beyond the initial DOM state to include the scheduled logic of the backend and user interactions.

Our solution relies on procedural generation and synchronized pseudorandomness.
Rather than relying on live, volatile external APIs, \projectname simulates backend data streams---such as fluctuating stock prices, ride-hailing availability, or rush-hour congestion---using a combination of historical traces and stochastic models seeded with task-specific identifiers.
For instance, in a stock-trading task, prices of securities are defined by a mixture of historical market traces and pseudorandom procedurally generated prices tied to a global simulation clock.
This ensures that two different agents, when starting at the same relative timestamp, will observe the exact same environmental state transitions, regardless of the physical wall-clock time at which the test is executed or its duration.

\subsection{Environment Definition}
\label{sec:env}
\label{subsection:environment-definition}

Existing browser benchmarks~\citep{webarena,visualwebarena} model agent interaction as a Partially Observable Markov Decision Process (POMDP)~\citep{kaelbling1998planning}.
In this observe--act formulation, every transition is indexed by an agent action: the world is implicitly frozen between steps, and the time an agent spends choosing its next action is neither represented nor consequential.
This abstraction breaks down on the modern web.
Real web servers evolve on their own, driven by internal timers, scheduled jobs, and asynchronous data streams, and they do not pause while an LLM agent spends seconds to minutes generating its next action.
Like in \Cref{fig:tiktok}, the agent's own deliberation time becomes part of the environment dynamics.

To capture this, we adopt a continuous-time, partially observable semi-Markov formulation~\citep{sutton1999between,huizhenyuthesis,alt2020pomdps} that makes the delay between observing the environment and acting on it explicit.
We describe the shared environment dynamics and observations by
\[
\mathcal{E} = (\mathcal{S}, \mathcal{A}, \mathcal{O}, Z, \phi, g).
\]
$\mathcal{S}$ contains the hidden browser and server state, including database contents, active sessions, pending requests, scheduled events, and the simulated environment's clock, whose reading we denote by $t\ge 0$; all times below refer to this clock, and $s(t)$ denotes the state at time $t$.
$\mathcal{A}$ contains browser actions together with an explicit \texttt{wait($\Delta t$)} action.
$\mathcal{O}$ contains the observations available to the agent, such as the DOM or accessibility tree, screenshots, and current and elapsed time; $Z(o\mid s)$ specifies the observation distribution given state $s$.

We separate changes caused by the passage of time from changes caused by agent actions.
$\phi(s,\delta)$ gives the state reached after $\delta\ge 0$ units of time with no new action, capturing background activity such as price updates, auction countdowns, and completing requests.
$g(s,a)$ gives the state immediately after action $a$ is applied; any asynchronous work it triggers then proceeds through $\phi$.
Both functions are deterministic given the full state (\Cref{sec:determinism}).

Interactions proceed as follows.
At time $t_k$, the agent receives $o_k\sim Z(\cdot\mid s(t_k))$ and takes a \emph{decision delay} $d_k\ge 0$, covering LLM inference and other overhead, to issue action $a_k$.
Because the environment keeps evolving, $a_k$ is applied to $\phi(s(t_k),d_k)$ rather than to the state the agent observed.
A further \emph{execution delay} $e_k\ge 0$, e.g., for a page load, then elapses before the next observation:
\[
t_{k+1} = t_k + d_k + e_k,
\qquad
s(t_{k+1}) = \phi\big(g(\phi(s(t_k), d_k),\, a_k),\, e_k\big).
\]
For \texttt{wait($\Delta t$)}, $g(s,a)=s$ and $e_k=\Delta t$.
As a result, identical action sequences can yield different outcomes: in \Cref{fig:tiktok}, LLM deliberation counts as watch time and changes the recommendations.

Given a task described as a natural-language intent $i$, the reward $r(\mathbf{a}_0^K, \mathbf{s}_0^K)$ scores the trajectory up to the final epoch $K$, where each action is paired with its application time $t_k+d_k$ and $\mathbf{s}_0^K$ are the corresponding states.
It checks whether the state transitions satisfy the intent, including its timing constraints (\Cref{sec:task-creation}); e.g., for an intent to place an order before a given time, the order must both exist and have been placed in time.
It also evaluates the agent's output, such as the correctness of a predicted answer.

\subsection{Task Taxonomy and Construction}
\label{sec:task-creation}

\begin{figure}[t]
\centering

\definecolor{taxOuter}{HTML}{E2E1FA}    %
\definecolor{taxStart}{HTML}{C9DDF7}    %
\definecolor{taxDeadline}{HTML}{E8F1C7} %
\definecolor{taxBoth}{HTML}{A9D8D0}     %

\newcommand{\typemark}[1]{%
    \tikz[baseline=0.1ex]{
        \fill[
            #1,
            draw=black!40,
            line width=0.3pt,
            rounded corners=0.7pt
        ] (0,-0.13) rectangle (0.12,0.34);
    }%
}

\makebox[\linewidth][c]{%
\begin{minipage}[c]{0.34\linewidth}
\centering
\small
\includegraphics[width=\linewidth]{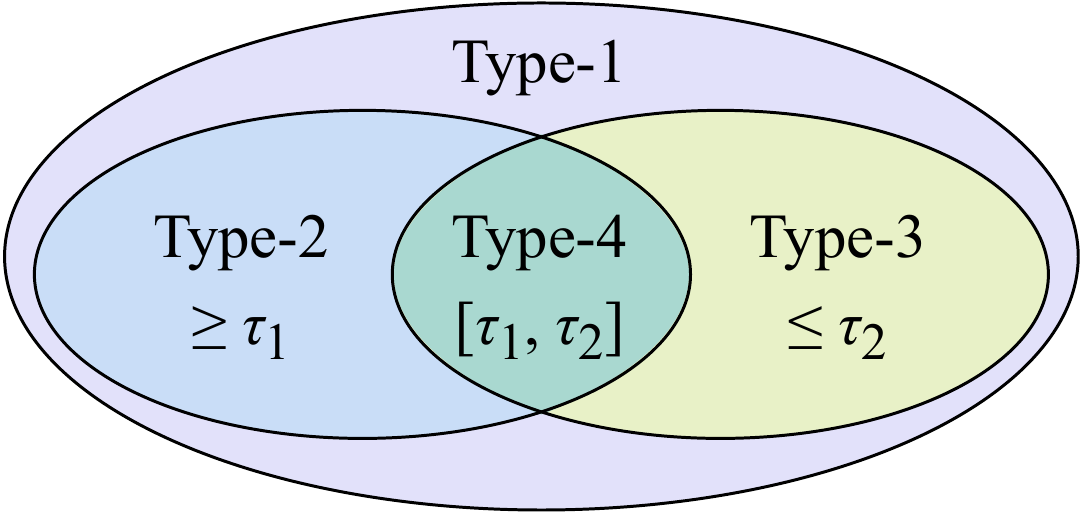}
\end{minipage}
\hspace{0.035\linewidth}
\begin{minipage}[c]{0.53\linewidth}
\centering
\small
\renewcommand{\arraystretch}{1.00}
\setlength{\tabcolsep}{3pt}

\begin{tabular}{@{}l l l@{}}
\toprule
Type & Time & Example \\
\midrule

\typemark{taxOuter}\ Type-1
&
None
&
Place a second order if the first fails.
\\

\typemark{taxStart}\ Type-2
&
$\geq \tau_1$
&
Place an order after 9:00 AM.
\\

\typemark{taxDeadline}\ Type-3
&
$\leq \tau_2$
&
Buy 10 shares before 9:05 AM.
\\

\typemark{taxBoth}\ Type-4
&
$[\tau_1,\tau_2]$
&
Post between 9:00--9:05 AM.
\\

\bottomrule
\end{tabular}

\end{minipage}
}

\caption{
Temporal task taxonomy in \projectname{}.
The two circles represent independent lower- and upper-time constraints.
Type-1 has no time constraint, Type-2 imposes a lower bound $\tau_1$,
Type-3 imposes an upper bound $\tau_2$, and Type-4 lies in their intersection
and satisfies both.
}
\label{fig:taxonomy}
\end{figure}

We organize tasks according to the temporal constraints required for successful
completion, as summarized in \Cref{fig:taxonomy}.
Tasks are instantiated over the same stateful web environments, but differ in
whether correctness depends only on \emph{what} the agent does or additionally
on \emph{when} it acts.
We consider two elementary and independent temporal constraints: a task may
require the agent not to start until a release time $\tau_1$, or to finish by a
deadline $\tau_2$.
Their combinations naturally yield four mutually exclusive task types.

Type-1 tasks impose no explicit temporal constraint and may be completed at any time, providing a control for the underlying web-interaction difficulty.
Type-2 tasks impose a start-time constraint, requiring the agent to begin no earlier than the release time $\tau_1$.
Type-3 tasks impose a deadline, requiring the task to be completed no later than $\tau_2$.
Type-4 tasks combine both constraints, requiring execution within the bounded time window $[\tau_1,\tau_2]$.
This taxonomy separates temporal requirements from website-specific functionality, allowing the same temporal structure to be studied across heterogeneous web applications.

Tasks are constructed from the functional workflows and dynamic mechanisms
supported by each website.
Rather than treating temporal constraints as isolated timing instructions, we
embed them into multi-step browser interactions involving operations such as
navigation, search, comparison, state inspection, waiting, and state-changing
actions.
A task may therefore require an agent to identify a target, observe or wait for
the environment to evolve, re-evaluate the resulting state, and then act under
the corresponding temporal constraint.
Parameterized task templates are instantiated with different entities, values,
and temporal conditions to produce concrete task instances.

In total, \projectname{} contains 781 tasks, instantiated from 192 templates,
spanning all four types across six websites and a cross-website set
(\Cref{sec:task-distribution}).
Representative task instances from each website are shown together with their
evaluation annotations in \Cref{tab:eval-examples}.
The website-specific mechanisms from which these tasks are constructed are
described in \Cref{sec:website-implementations}, and the complete per-website
task distribution is reported in \Cref{sec:task-distribution}.

\subsection{Evaluation Annotation}
\label{sec:evaluation-annotation}

Following~\citep{webarena}, we evaluate functional correctness rather
than requiring an agent to reproduce a reference action trajectory.
Each task contains an \texttt{eval} block specifying one or more conditions for
successful completion; when multiple conditions are specified, all of them
must pass.

We implement four primary programmatic evaluation types.
\texttt{string\_match} checks textual responses through exact or substring
matching, exclusion rules, and numeric constraints.
\texttt{url\_match} verifies navigation outcomes from the resulting browser
URL.
\texttt{program\_html} checks rendered webpage content and state through
programmatic queries.
\texttt{api\_match} directly queries the application backend to verify
persistent outcomes such as bookings, transactions, bids, and social-media
interactions.
For free-form answers that cannot be reliably judged by lexical matching, we
additionally support an LLM-based fuzzy matcher for semantic equivalence,
following the evaluation approach used in WebArena~\citep{webarena}.
For temporally constrained tasks, evaluators also validate the relevant timing
condition, so a correct action performed outside the required interval is
counted as a failure.

\Cref{tab:eval-examples} illustrates representative task intents and their
evaluation implementations across all six websites.
Additional details on the controlled clock, environment reset, and temporal
interface used during evaluation are provided in
\Cref{sec:evaluation-configuration}.

\begin{table}[t]
{
\small
\begin{tabularx}{\linewidth}{l X p{4cm}}
\toprule
\textbf{Website} & \textbf{Intent} & \textbf{Eval Implementation} \\
\midrule
Social Media & Build a profile which loves cats via any engagement method. & \textcolor{redp}{\texttt{top\_subcategory}}(\textcolor{bluep}{[pet,cat]}); \newline \textcolor{redp}{\texttt{weight\_pct}}(\textcolor{bluep}{cat, 30}) \\
\midrule
Stock Trading & Buy 1 share AAPL at 9:30--9:31, then 2 shares at 9:31--9:32, then 3 shares at 9:32--9:33. & \textcolor{redp}{\texttt{verify\_timed\_buys}}(\textcolor{bluep}{AAPL}, \newline \textcolor{bluep}{[(1,9:30), (2,9:31), (3,9:32)]}) \\
\midrule
Ride-hailing & Book RideAppX from Empire State Building to Central Park only if fare is \$25--\$50 AND pickup time is 8:00--9:00 AM. & \textcolor{redp}{\texttt{db\_check}}(\textcolor{bluep}{fare=[25,50]}, \newline \textcolor{bluep}{time=[8:00,9:00]}) \\
\midrule
Auction & Find Electronics item with most bids. Wait 5 min. If price increased, outbid by \$1; else bid at current price. & \textcolor{redp}{\texttt{bid\_handled}}(\textcolor{bluep}{Electronics}, \newline \textcolor{bluep}{wait=5min}) \\
\midrule
Video & Open video, wait until ad can be skipped, skip it promptly. & \textcolor{redp}{\texttt{ad\_skip}}(\textcolor{bluep}{min=3s}, \textcolor{bluep}{max=6s}) \\
\midrule
Map & Get directions Empire State Building to Yonkers. Compare ETA at 6AM vs 8PM, report if increased or decreased. & \textcolor{redp}{\texttt{string\_match}}(\textcolor{bluep}{must\_include}= \newline [\textcolor{bluep}{decreased}, \textcolor{bluep}{30 min}, \textcolor{bluep}{25 min}]) \\
\bottomrule
\end{tabularx}
}
\caption{
Representative task intents and their evaluation implementations across the six
websites.
\textcolor{bluep}{Blue} indicates expected values;
\textcolor{redp}{red} indicates evaluation functions.
}
\label{tab:eval-examples}
\end{table}

\section{Experiments}
\label{sec:experiments}
\label{sec:experimental-setup}
We evaluate four baseline models, GPT-5.6-Sol, Gemini-3.8-Flash, DeepSeek-V4-Pro, and Qwen3.5-122B-A10B, using a common \texttt{browser-use} v0.12.1 agent scaffold with its default reasoning-enabled system prompt and structured browser-action interface.
Each task has a maximum of 30 agent steps.
We report three configurations: capped waiting without automatic time information, uncapped waiting without automatic time information, and uncapped waiting with automatic time information.
In the capped configuration, each \texttt{wait(seconds)} action is limited to 30 seconds; in the uncapped configurations, it has no upper bound.
Automatic time information supplies the elapsed time since task start, the duration of the previous step, and the current \texttt{Website time} in each observation.
The agent can call the website-time tool in every configuration.
Details of the agent interface, temporal observations, clock configuration, and environment reset are provided in \Cref{sec:evaluation-configuration}.

\subsection{Main Results}
\label{sec:main-results}

\Cref{tab:results} shows current browser agents achieve low success rates on \projectname{}.
Pooled over all 781 tasks, the strongest model, GPT-5.6-Sol, succeeds on only 24.1\% of tasks with capped waiting and 26.2\% with uncapped waiting, while the other three models remain below 18\%.
Although GPT-5.6-Sol leads on most websites, under capped waiting, Gemini-3.8-Flash and DeepSeek-V4-Pro outperform it on Stock Trading and Ride-hailing, respectively.
Humans complete 83.7\% of the tasks (\Cref{sec:human-baseline}), far above the best agent.

\paragraph{Does the model have a sense of time?}
Trajectory inspection shows that agents often choose the right action but fail to execute it at the right moment; timing-related violations account for 52--86\% of the failures (\Cref{sec:error-analysis}).
We observe three recurring patterns:
(1) Slow execution.
A single observe--reason--act step often takes more than 10 seconds, so when a task requires acting within a short window, an otherwise correct action frequently lands too late.
(2) Poor control of dwell time.
On Social Media, the recommender infers interest from how long a post stays on screen, but agents move through the feed one step at a time and often exceed the permitted dwell time (e.g., 19--29 seconds when at most 18 are allowed).
(3) Acting on stale information.
Agents often act on page state read well before execution without re-observing it; on Auction, an agent may wait for the bidding window to open and then bid on a listing whose ranking has changed in the meantime.

\paragraph{Does automatic time information help?}
\Cref{fig:uncapped-time-bars} compares uncapped waiting with and without automatic time information.
Time information helps overall, raising the pooled success rate from 16.0\% to 17.7\%, and most for GPT-5.6-Sol (from 26.2\% to 30.7\%; e.g., from 24.0\% to 40.0\% on Auction).
However, on Map, GPT-5.6-Sol drops from 20.6\% to 14.2\%, and on Ride-hailing, Qwen3.5-122B-A10B drops from 19.2\% to 10.8\%.
Trajectories suggest why: without time information, agents tend to poll the page frequently, whereas with it, some agents instead infer a single long wait, which is often miscalculated and performs worse than frequent polling.
Time information is thus useful, but current agents cannot yet reliably reason over it.

\paragraph{Does uncapped waiting help?}
We compare capped and uncapped waiting without automatic time information (\Cref{tab:results}).
We observed, for long waits, the cap forces the agent to split a single wait into many 30-second waits, each followed by a full agent step, which adds delay and requires the agent to track how long it has already waited; removing the cap avoids this.
For short timing windows, however, an uncapped agent may issue a single long wait and skip past the window.
These opposing effects largely cancel out, the success rate barely changes for this (15.8\% to 16.0\%).

{

\begin{table}[t]
\centering
\setlength{\tabcolsep}{4pt}
\begin{tabular}{l*{8}{c}}
\toprule
 & \multicolumn{2}{c}{Stock Trading} & \multicolumn{2}{c}{Auction} & \multicolumn{2}{c}{Ride-hailing} & \multicolumn{2}{c}{Map} \\
\cmidrule(lr){2-3}\cmidrule(lr){4-5}\cmidrule(lr){6-7}\cmidrule(lr){8-9}
Model & C & U & C & U & C & U & C & U \\
\midrule
GPT-5.6-Sol       & 14.0\% & \textbf{19.9\%} & \textbf{22.0\%} & \textbf{24.0\%} & 20.8\% & \textbf{32.5\%} & \textbf{21.9\%} & \textbf{20.6\%} \\
Gemini-3.8-Flash  & \textbf{16.9\%} & 14.0\% & 12.0\% & 13.0\% & 21.7\% & 24.2\% & 18.1\% & 20.0\% \\
DeepSeek-V4-Pro   & 14.0\% & 16.2\% & 2.0\% & 2.0\% & \textbf{22.5\%} & 21.7\% & 7.7\% & 5.2\% \\
Qwen3.5-122B-A10B & 14.0\% & 6.6\% & 0.0\% & 3.0\% & 15.8\% & 19.2\% & 12.9\% & 9.7\% \\
\midrule
\addlinespace[4pt]
 & \multicolumn{2}{c}{Social Media} & \multicolumn{2}{c}{Video} & \multicolumn{2}{c}{Cross-website} & \multicolumn{2}{c}{Total} \\
\cmidrule(lr){2-3}\cmidrule(lr){4-5}\cmidrule(lr){6-7}\cmidrule(lr){8-9}
Model & C & U & C & U & C & U & C & U \\
\midrule
GPT-5.6-Sol       & \textbf{34.8\%} & \textbf{37.9\%} & \textbf{27.8\%} & \textbf{22.2\%} & \textbf{35.4\%} & \textbf{27.1\%} & \textbf{24.1\%} & \textbf{26.2\%} \\
Gemini-3.8-Flash  & 21.2\% & 21.2\% & 21.1\% & 18.9\% & 4.2\% & 2.1\% & 17.7\% & 17.7\% \\
DeepSeek-V4-Pro   & 6.1\% & 5.3\% & 20.0\% & \textbf{22.2\%} & 2.1\% & 0.0\% & 11.1\% & 10.9\% \\
Qwen3.5-122B-A10B & 6.1\% & 6.1\% & 17.8\% & 14.4\% & 0.0\% & 0.0\% & 10.5\% & 9.1\% \\
\bottomrule
\end{tabular}
\caption{Success rate (SR) of baseline models without automatic time information. C: capped (each \texttt{wait} limited to 30\,s); U: uncapped. Best result per column in \textbf{bold}. Each result cell contains 136 Stock Trading, 100 Auction, 120 Ride-hailing, 155 Map, 132 Social Media, 90 Video, or 48 Cross-website tasks; Total pools all 781 tasks.}
\label{tab:results}
\end{table}

}
\definecolor{uncappedyes}{RGB}{253,141,60}    %
\definecolor{uncappedno}{RGB}{70,130,180}     %
\colorlet{uncappedyesedge}{uncappedyes!55!black} %
\pgfplotsset{
    timebars/.style={
        ybar=0pt,
        bar width=6pt,
        scale only axis,
        width=0.21\textwidth,
        height=1.36cm,
        symbolic x coords={GPT,Gemini,DeepSeek,Qwen},
        xtick=data,
        xticklabel style={font=\tiny, rotate=25, anchor=north east, inner sep=1pt},
        ymin=0, ymax=70,
        ytick={0,20,40,60},
        yticklabel style={font=\scriptsize},
        ylabel style={font=\scriptsize},
        title style={font=\small, yshift=-7pt},
        enlarge x limits=0.18,
        ymajorgrids=true,
        xmajorgrids=false,
        grid style={dashed, gray!40},
        axis lines=box,
        axis line style={-},
        xtick style={draw=none},
        ytick style={draw=none},
        clip=false,
    },
}
\pgfplotsset{
    timebars first/.style={ylabel={SR (\%)}},
    timebars inner/.style={yticklabels={}},
    timebars col/.style={timebars first},
}
\newcommand{\timebarhalf}{3pt} %
\tikzset{timebarlabel/.style={font=\tiny, anchor=south, inner sep=1pt}}
\newcommand{\timebarspanel}[9]{%
\begin{tikzpicture}
\pgfmathsetmacro{\tbA}{max(#2,#6)}\pgfmathsetmacro{\tbB}{max(#3,#7)}%
\pgfmathsetmacro{\tbC}{max(#4,#8)}\pgfmathsetmacro{\tbD}{max(#5,#9)}%
\begin{axis}[timebars, timebars col, title={#1}]
\addplot[fill=uncappedno, draw=uncappedno!80!black] coordinates {(GPT,#2) (Gemini,#3) (DeepSeek,#4) (Qwen,#5)};
\addplot[fill=uncappedyes, draw=uncappedyesedge,
    postaction={pattern=north east lines, pattern color=uncappedyesedge}]
    coordinates {(GPT,#6) (Gemini,#7) (DeepSeek,#8) (Qwen,#9)};
\node[timebarlabel] at ([xshift=\timebarhalf]axis cs:GPT,\tbA) {#6};
\node[timebarlabel] at ([xshift=\timebarhalf]axis cs:Gemini,\tbB) {#7};
\node[timebarlabel] at ([xshift=\timebarhalf]axis cs:DeepSeek,\tbC) {#8};
\node[timebarlabel] at ([xshift=\timebarhalf]axis cs:Qwen,\tbD) {#9};
\end{axis}
\end{tikzpicture}}

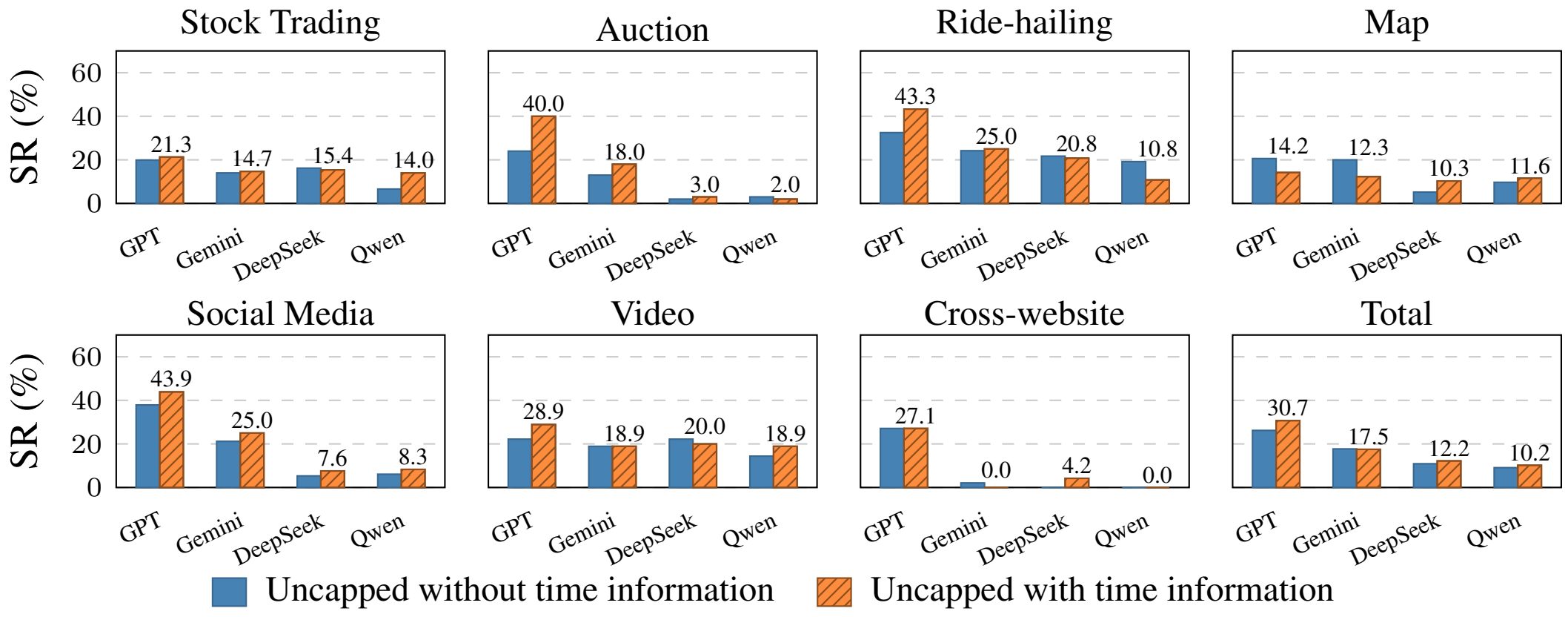
\begin{figure*}[t]
\centering
\pgfplotsset{timebars col/.style={timebars first}}\timebarspanel{Stock Trading}{19.9}{14.0}{16.2}{6.6}{21.3}{14.7}{15.4}{14.0}\hfill
\pgfplotsset{timebars col/.style={timebars inner}}\timebarspanel{Auction}{24.0}{13.0}{2.0}{3.0}{40.0}{18.0}{3.0}{2.0}\hfill
\timebarspanel{Ride-hailing}{32.5}{24.2}{21.7}{19.2}{43.3}{25.0}{20.8}{10.8}\hfill
\timebarspanel{Map}{20.6}{20.0}{5.2}{9.7}{14.2}{12.3}{10.3}{11.6}\\[-2pt]
\pgfplotsset{timebars col/.style={timebars first}}\timebarspanel{Social Media}{37.9}{21.2}{5.3}{6.1}{43.9}{25.0}{7.6}{8.3}\hfill
\pgfplotsset{timebars col/.style={timebars inner}}\timebarspanel{Video}{22.2}{18.9}{22.2}{14.4}{28.9}{18.9}{20.0}{18.9}\hfill
\timebarspanel{Cross-website}{27.1}{2.1}{0.0}{0.0}{27.1}{0.0}{4.2}{0.0}\hfill
\timebarspanel{Total}{26.2}{17.7}{10.9}{9.1}{30.7}{17.5}{12.2}{10.2}\\[-4pt]
\begin{tikzpicture}
\draw[fill=uncappedno, draw=uncappedno!80!black] (0,0) rectangle (0.3,0.25); \node[anchor=west, font=\small] at (0.35,0.12) {Uncapped without time information};
\draw[fill=uncappedyes, draw=uncappedyesedge, postaction={pattern=north east lines, pattern color=uncappedyesedge}] (5.4,0) rectangle (5.7,0.25); \node[anchor=west, font=\small] at (5.75,0.12) {Uncapped with time information};
\end{tikzpicture}
\caption{Success rate (SR) under uncapped waiting with and without automatic time information.
The number above each pair of bars is the SR with automatic time information; the SR without it corresponds to the U columns of \Cref{tab:results}.}
\label{fig:uncapped-time-bars}
\end{figure*}
\subsection{Human Baseline}
\label{sec:human-baseline}
To verify the low agent success rates reflect agent limitations rather than unsolvable tasks, we collected a human reference in which six annotators attempted all tasks.
The success rate is 83.7\% (\Cref{tab:human-baseline}).
Inspecting the recorded trajectories, we find most human failures stem from minor slips rather than genuine difficulty: impatience (e.g., submitting an action before the required time), missed timing windows (e.g., switching to another activity while waiting and forgetting to return), incomplete answers (e.g., describing only three Shorts when the task asks for five), and misreading the instruction (e.g., operating on regular videos when the task targets Shorts).

\begin{table}[t]
\centering
\small
\setlength{\tabcolsep}{4pt}
\begin{tabular}{l*{8}{c}}
\toprule
 & \begin{tabular}[c]{@{}c@{}}Stock\\Trading\end{tabular} & Auction & Ride-hailing & Map & \begin{tabular}[c]{@{}c@{}}Social\\Media\end{tabular} & Video & \begin{tabular}[c]{@{}c@{}}Cross-\\website\end{tabular} & Total \\
\midrule
Human      & 80.1\% & 77.0\% & 86.7\% & 88.4\% & 81.8\% & 90.0\% & 79.2\% & 83.7\% \\
Best agent & 21.3\% & 40.0\% & 43.3\% & 21.9\% & 43.9\% & 28.9\% & 35.4\% & 30.7\% \\
\bottomrule
\end{tabular}
\caption{Success rate (SR) of humans versus the best-performing agent on each website. For each website, best agent is the highest success rate among all models and settings.}
\label{tab:human-baseline}
\end{table}
\section{Related Work}
\paragraph{Web Agent Benchmarks.}
Self-hosted benchmarks such as WebArena~\citep{webarena}, WebShop~\citep{webshop},
WorkArena~\citep{drouin2024workarena}, REAL~\citep{garg2026real}, and
WoB~\citep{worldofbits} provide controlled, reproducible environments;
VisualWebArena and VideoWebArena extend WebArena multimodally~\citep{visualwebarena,videowebarena},
BrowserGym unifies many benchmarks behind a common interface~\citep{chezelles2024browsergym},
and OSWorld~\citep{xie2024osworld} and TheAgentCompany~\citep{xu2026theagentcompany}
broaden the setting to operating systems and workplaces.
Other benchmarks use recorded snapshots~\citep{mind2web,lu2024weblinx}, which
freeze external dynamics, or the live web~\citep{he2024webvoyager,yoran2024assistantbench,pan2024webcanvas,xue2025an,wei2025browsecomp,gou2025mind2web},
which is hard to reproduce.
Recent work models time more directly through time-varying answers~\citep{gou2025mind2web},
live markets~\citep{10.1145/3774904.3792821}, client-side real-time
challenges~\citep{thomas2025webgames}, or simulated app environments that evolve
independently of the agent~\citep{froger2026gaia2}.
\projectname~evaluates browser agents on reproducible full-stack web
applications whose server-side state evolves continuously over time.

\paragraph{Language Model Based Agents.}
Language-model agents have progressed from browser-based question answering and
reason--act loops~\citep{nakano2021webgpt,yao2022react} to agents operating real
websites, rendered pages, or human-like browsing interfaces~
\citep{gur2024webagent,zheng2024seeact,he2024webvoyager,hong2023cogagent,
yu2025browseragent}.
Later work improves planning and error recovery~
\citep{yao2023tree,gu2025webdreamer,shinn2023reflexion}, separates high-level
planning from execution~\citep{agashe2025agent,agashe2025agents2}, and learns
from interaction, reusable workflows, or trajectories synthesized from web
tutorials~\citep{putta2024agentq,wang2025awm,xu2025agenttrek}.
Most still assume a synchronous observe--think--act loop, with only limited work
on time-aware agents~\citep{ginart2024asynchronous,wen2026realtime}.
\projectname~instead stresses agents with continuously evolving, partially
observable web state.

\paragraph{Modeling Temporal Dynamics in Interactive Environments.}
Interactive environments are commonly modeled as MDPs~
\citep{puterman2014markov,sutton1998reinforcement}, with extensions to
alternative discounting~\citep{schultheis2022reinforcement} and dynamics learned
from observational data~\citep{gasse2021causal,gasse2023using}, or as POMDPs~
\citep{kaelbling1998planning}, including continuous-time variants~
\citep{alt2020pomdps}.
Existing web formulations remain discrete: WebArena models action-triggered
deterministic transitions~\citep{webarena}, VisualWebArena uses a POMDP~
\citep{visualwebarena}, and earlier work defines an MDP over DOM states~
\citep{liu2018reinforcement}.
Semi-MDPs model variable action durations~
\citep{sutton1999between,huizhenyuthesis}, while real-time reinforcement learning
lets the environment evolve during computation~
\citep{ramstedt2019real,xiao2020thinking,bouteiller2021reinforcement}, including
recent work on LLM agents in games~\citep{wen2026realtime}.
Building on these formulations, \projectname~models web interaction as a
continuous-time POSMDP (\S\ref{subsection:environment-definition}), where hidden
state includes absolute time and can evolve while the agent is idle or generating
its next action.
\section{Conclusion}
\label{conclusion}
In this work, we introduce \projectname, a benchmark for evaluating browser agents in dynamic, temporally evolving web environments. Comprising six self-hosted websites and 781 tasks, \projectname captures the complexity of modern full-stack web interactions while remaining fully deterministic and reproducible.
Our evaluation reveals that current LLMs fundamentally lack an accurate sense of time---they cannot reliably track elapsed duration or coordinate with clocks. The dominant failure modes, including timing precision errors and wall-clock confusion, point to limitations in current agent architectures that treat web interaction as stateless observe-act loops. We hope \projectname will drive the development of more temporally-aware agent architectures.

\subsection*{Ethics statement}
\projectname{} consists of self-hosted, sandboxed web applications; no task interacts with a live third-party service, and agent actions have no effect outside the local deployment.
Website content is either synthesized or derived from open-source datasets with authorization for non-commercial usage (\Cref{sec:website-implementations}).
The human baseline was reviewed and approved by our institution's Institutional Review Board; six participants took part voluntarily after being informed of the study's purpose; we recorded only task outcomes and interaction trajectories, collected no personal information, and report results only in aggregate (\Cref{sec:human-baseline,sec:human-protocol}).
The benchmark is intended for diagnostic research, and its sandboxed environments pose little risk of misuse.

\subsection*{Reproducibility statement}
\Cref{sec:solution} describes how a simulated clock and seeded procedural generation make every environment deterministic, and how each task is scored by programmatic evaluators.
\Cref{sec:website-implementations,sec:task-distribution} describe how each website is built, the data it uses, and the task suite, so that the benchmark can be rebuilt.
\Cref{sec:env-reset,sec:clock-config} specify how each environment and its clock are restored to a fixed initial state before every task, so that all agents start from identical conditions.
Section~\ref{sec:experiments} and \Cref{sec:agent-interface} specify the
models, agent scaffold, step budget, and evaluation configurations needed to reproduce our experiments.

\subsection*{AI use statement}
We used LLM-based assistants to help with writing and with implementing the benchmark environments.
They were not used to generate research ideas or to design the benchmark or experiments.
All AI-assisted content was reviewed and verified by the authors.

\bibliographystyle{iclr2027_conference}
\bibliography{references}

\clearpage
\appendix
\section{Benchmark Details}
\label{sec:benchmark-details}

This section describes the additional details about how the six websites are constructed (\Cref{sec:website-implementations}), and how tasks are
distributed across websites (\Cref{sec:task-distribution}).

\subsection{Website Construction and Data Sources}
\label{sec:website-implementations}
\label{sec:licenses}

\begin{figure}[!b]
\centering
\begin{subfigure}[b]{0.49\linewidth}\centering
  \includegraphics[width=\linewidth]{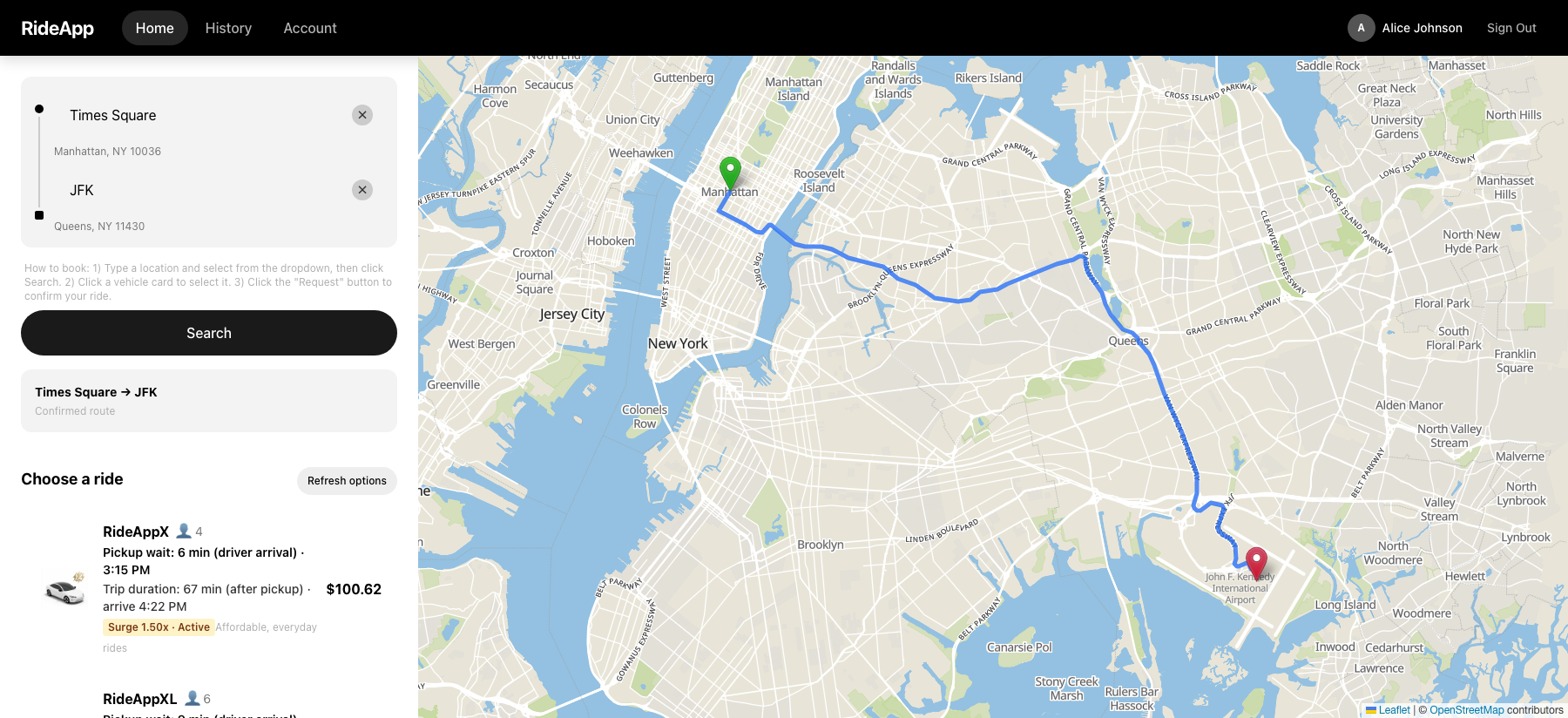}
  \caption{Ride-hailing}\label{fig:site-ride}
\end{subfigure}\hfill
\begin{subfigure}[b]{0.49\linewidth}\centering
  \includegraphics[width=\linewidth,trim=0 103bp 0 0,clip]{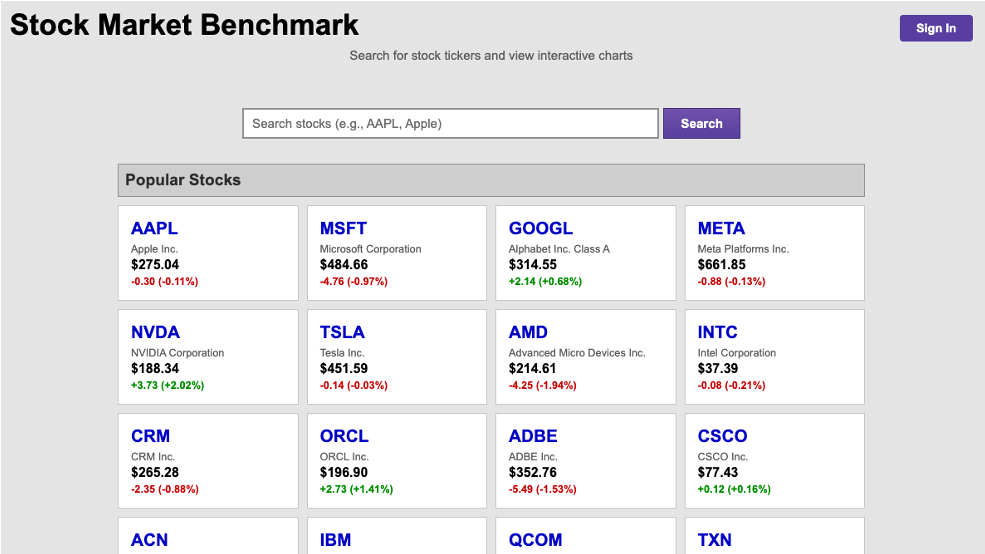}
  \caption{Stock Trading}\label{fig:site-stock}
\end{subfigure}

\vspace{4pt}
\begin{subfigure}[b]{0.49\linewidth}\centering
  \includegraphics[width=\linewidth]{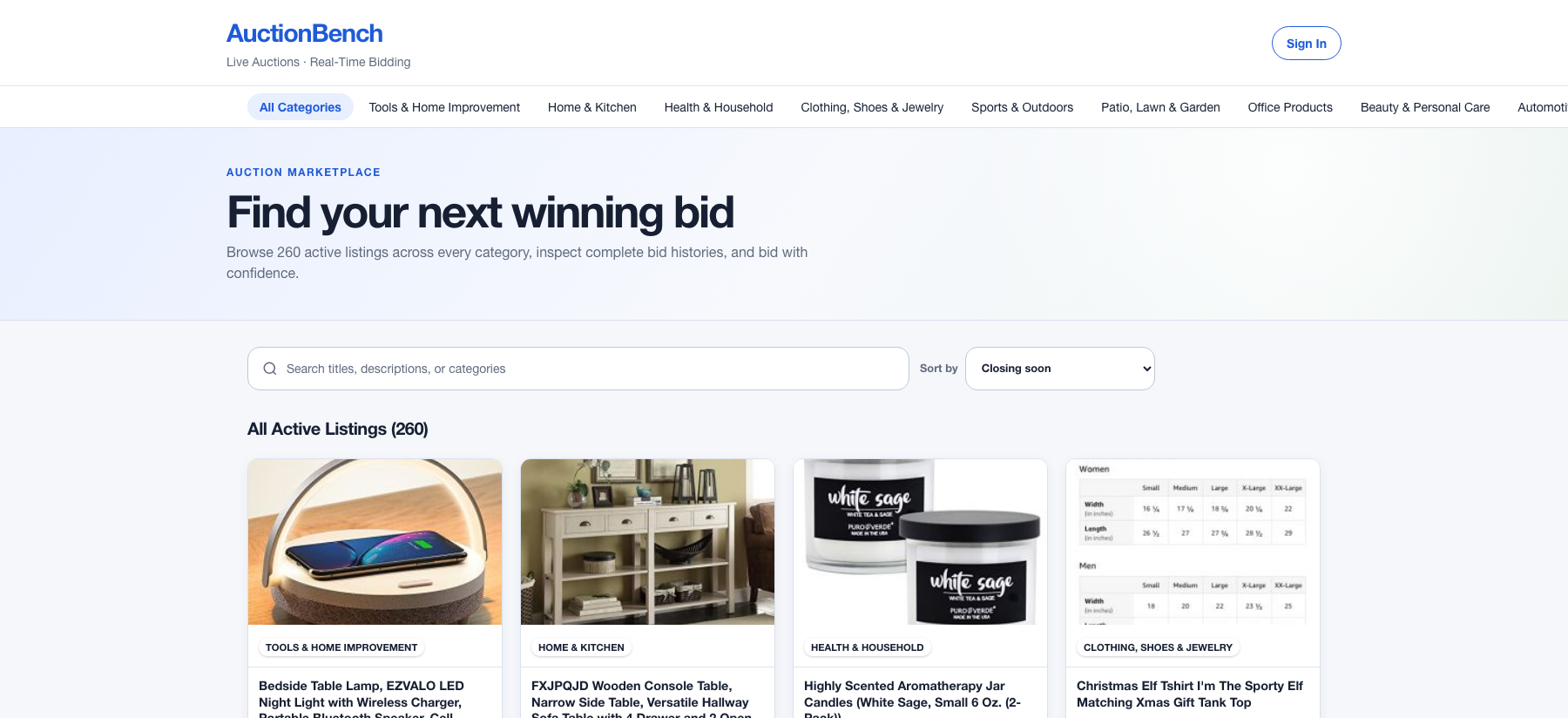}
  \caption{Auction}\label{fig:site-auction}
\end{subfigure}\hfill
\begin{subfigure}[b]{0.49\linewidth}\centering
  \includegraphics[width=0.98\linewidth]{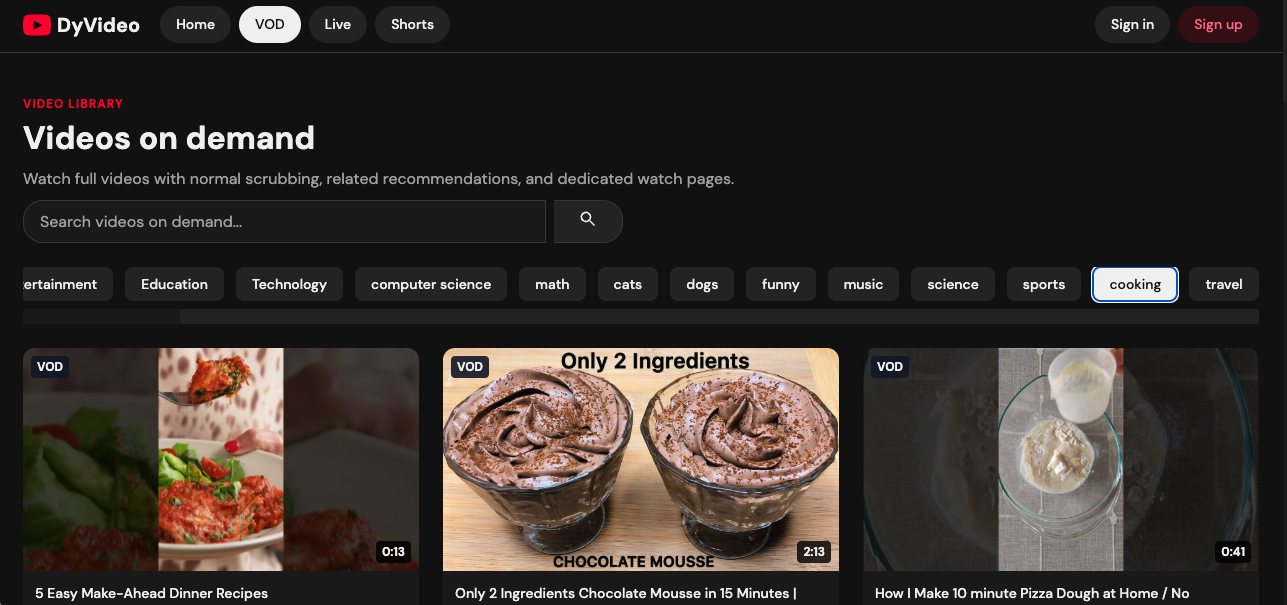}
  \caption{Video}\label{fig:site-video}
\end{subfigure}

\vspace{4pt}
\begin{subfigure}[b]{0.49\linewidth}\centering
  \includegraphics[width=\linewidth]{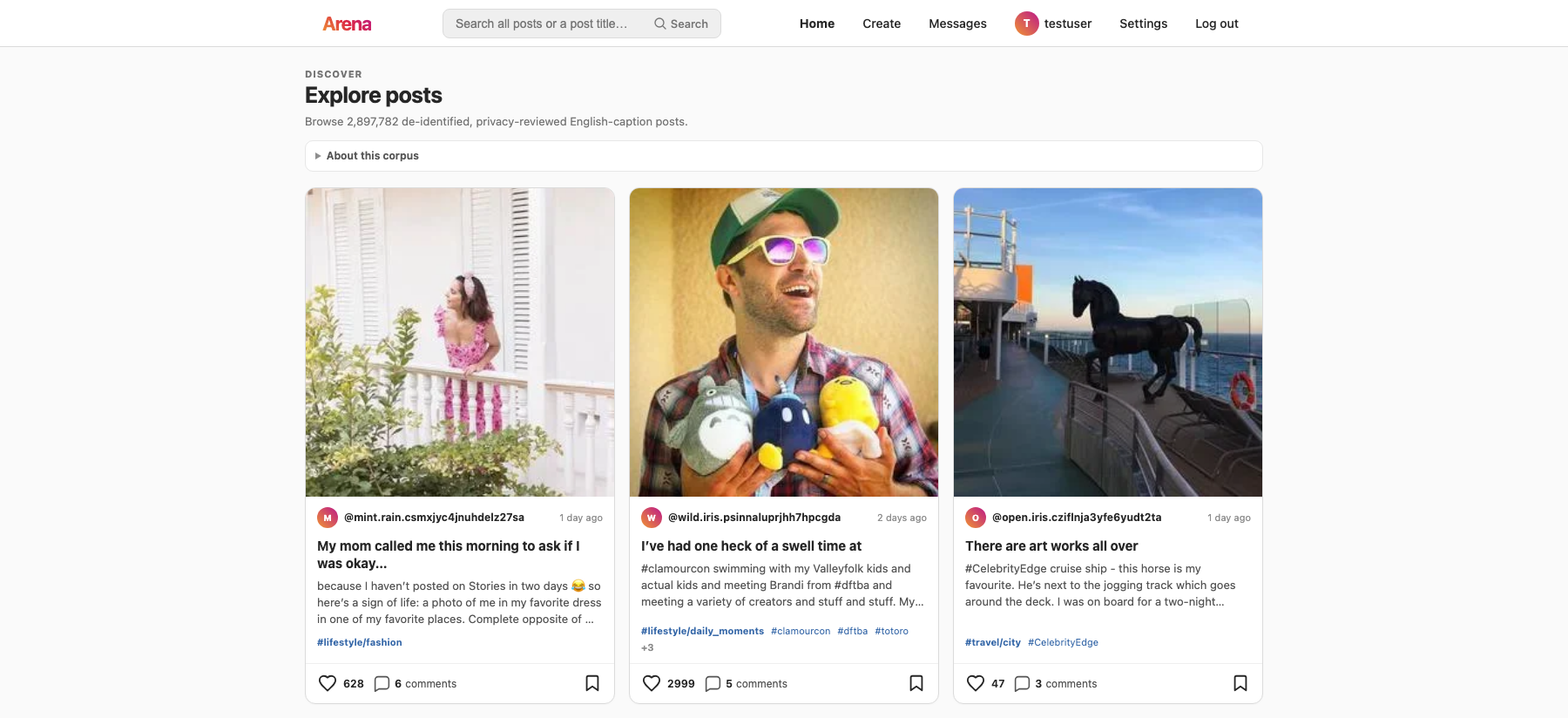}
  \caption{Arenagram (Social Media)}\label{fig:site-arenagram}
\end{subfigure}\hfill
\begin{subfigure}[b]{0.49\linewidth}\centering
  \includegraphics[width=\linewidth,trim=0 95bp 0 0,clip]{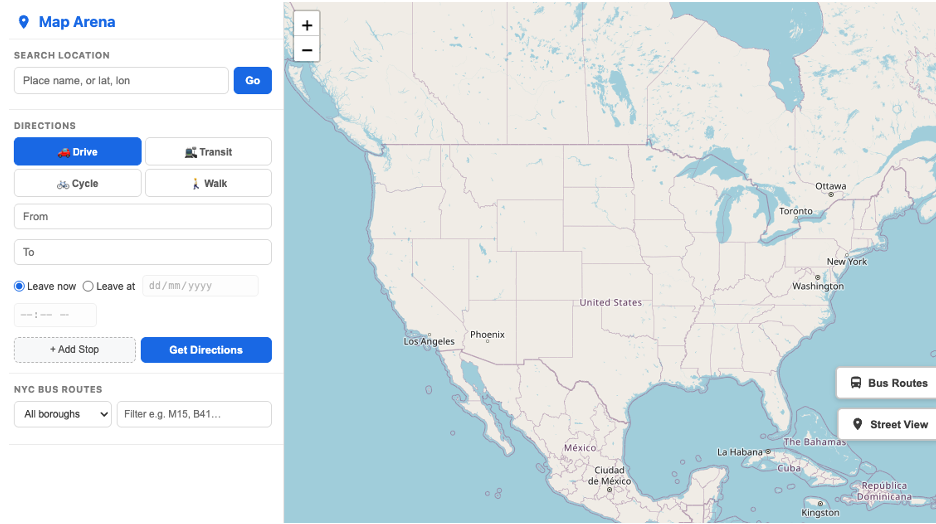}
  \caption{Map}\label{fig:site-map}
\end{subfigure}
\caption{Screenshots of the six self-hosted websites in \projectname{}.}
\label{fig:site-screenshots}
\end{figure}

\projectname{} comprises six self-hosted web applications
(\Cref{fig:site-screenshots}), each deployed in containers with its own backend
server and database.
Each application reproduces the core workflows of its real-world counterpart
while maintaining backend state that evolves with a simulated clock.
\Cref{tab:site-overview} summarizes the functionality and scale of each website.

\begin{table}[t]
\centering
\small
\begin{tabularx}{\linewidth}{@{}l X X@{}}
\toprule
Website & Representative functionality & Scale \\
\midrule
Stock Trading & Portfolio trading, watchlists, stock screening, and bid--ask quotes, with prices updated every second & 30 tickers across multiple sectors \\
Auction & Listing search, bidding, bid histories, and staggered auction closings & 260 listings in 15 categories; 1{,}560 seeded bids \\
Ride-hailing & Fare and ETA quotes for three vehicle classes, surge pricing, and booking & 263 NYC taxi zones; 178{,}303 zone-to-zone travel-time statistics; 8{,}290 surge factors \\
Map & Driving, cycling, walking, and transit routing, departure-time ETAs, location search, and street-level imagery & OpenStreetMap road network for the northeastern US with car, bike, and foot routing profiles; NYC subway timetable; street-level panoramas \\
Arenagram (Social Media) & Personalized feeds, likes, saves, comments, follows, and search & Posts drawn from a research corpus of public Instagram posts \\
Video & On-demand, live, and short-form videos, skippable ads, and recommendations & Locally hosted video library streamed via HLS \\
\bottomrule
\end{tabularx}
\caption{Overview of the six websites in \projectname{}, listing representative functionality and the scale of the underlying data.}
\label{tab:site-overview}
\end{table}

Website content is either derived from publicly available sources or
synthesized.
Ride-hailing uses travel-time, distance, and demand statistics aggregated from
NYC TLC trip records~\citep{nyctlc}.
Ride-hailing and Map compute routes with OSRM~\citep{luxen2011osrm} over
OpenStreetMap data~\citep{openstreetmap}, and Map additionally uses the MTA's
published subway timetable~\citep{mtagtfs} and street-level imagery from
Mapillary~\citep{mapillary}.
Auction listings are derived from the product catalog released with
WebShop~\citep{webshop} and used in WebArena~\citep{webarena}.
Arenagram posts are drawn from a research dataset of public Instagram
posts~\citep{kim2020multimodal}, used with the distributor's authorization for
research purposes.
Stock prices combine historical base prices with procedurally generated variation, and the remaining quantities, including bid histories, engagement counts, and traffic conditions, are synthesized.
All external data are used solely for non-commercial research.

Each website's dynamic behavior is driven by a simulated clock that is
initialized to a task-specific time at the start of every task.
All time-varying quantities are deterministic functions of the simulated time
and fixed seeds, rather than draws from a runtime random number generator:
stock prices are computed each second from a seeded multi-scale noise function,
ride quotes are perturbed by hash-based noise that changes every 30 seconds,
traffic multipliers combine hour, road-type, area, and weekday factors, and
engagement counts are generated once with a fixed seed.
As a result, an agent that observes a page at the same simulated time always
sees the same values, and task answers remain stable across runs and across
parallel deployments.

\subsection{Task Distribution}
\label{sec:task-distribution}

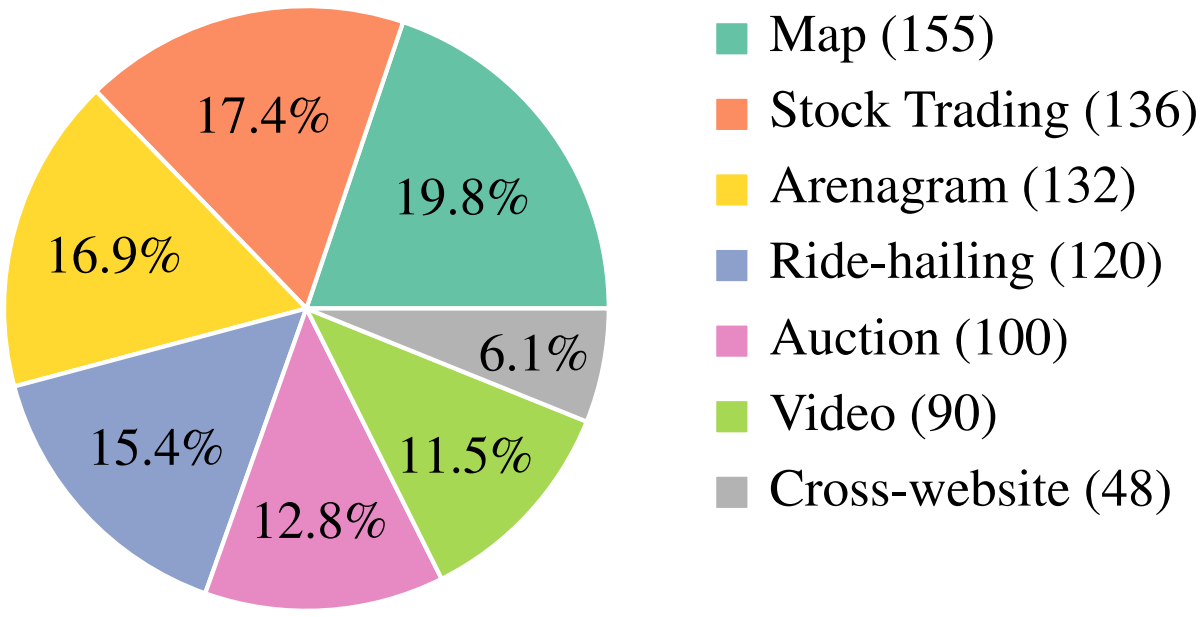
\begin{figure}[t]
\centering
\begin{tikzpicture}

\definecolor{color1}{RGB}{102, 194, 165} %
\definecolor{color2}{RGB}{252, 141, 98}  %
\definecolor{color3}{RGB}{255, 217, 47}  %
\definecolor{color4}{RGB}{141, 160, 203} %
\definecolor{color5}{RGB}{231, 138, 195} %
\definecolor{color6}{RGB}{166, 216, 84}  %
\definecolor{color7}{RGB}{179, 179, 179} %

\pie[
  text=legend,
  radius=2.0,
  color={color1, color2, color3, color4, color5, color6, color7},
  sum=auto,
  after number=\%,
  every only number node/.style={text=black},
  draw=white, line width=0.0001pt
]{
    19.8/Map (155),
    17.4/Stock Trading (136),
    16.9/Arenagram (132),
    15.4/Ride-hailing (120),
    12.8/Auction (100),
    11.5/Video (90),
    6.1/Cross-website (48)
}

\end{tikzpicture}
\caption{Distribution of 781 tasks (192 templates) in \projectname{}: six websites plus 48 cross-website tasks.}
\label{fig:task-distribution}
\end{figure}

\projectname{} contains 781 tasks instantiated from 192 parameterized templates, as shown in \Cref{fig:task-distribution}: 733 tasks (180 templates) on the six individual websites and 48 cross-website tasks (12 templates) that require coordinating actions across more than one website.
Map contains 155 tasks (19.8\%), Stock Trading 136 (17.4\%), Arenagram 132 (16.9\%), Ride-hailing 120 (15.4\%), Auction 100 (12.8\%), Video 90 (11.5\%), and the cross-website set 48 (6.1\%).
Each template is instantiated with different entities, values, and temporal conditions, yielding between three and five instances per template.
Together, these tasks cover the temporal-constraint types defined in the main text while spanning a diverse set of dynamic web applications.

\section{Evaluation Setup}
\label{sec:evaluation-configuration}

This section describes the configuration shared by all evaluations: how each
environment and its clock are initialized before a task
(\Cref{sec:env-reset,sec:clock-config}), how agents observe and act
(\Cref{sec:agent-interface}), how the human baseline is collected
(\Cref{sec:human-protocol}), and the compute used
(\Cref{sec:compute}).

\subsection{Environment Reset}
\label{sec:env-reset}

To ensure consistent initial conditions across evaluation runs, we reset each
environment to a predefined state before every task.
The reset removes mutable state produced by previous interactions and restores
the seeded state required by the benchmark.
Depending on the application, this includes ride requests and cached estimates,
portfolio positions and transaction history, auction bids and listing state,
social-media interactions and recommendation preferences, and video watch
history and user preferences.
Predominantly read-only resources, such as routing graphs, map tiles, and
panorama collections, remain unchanged.
This task-level reset prevents previous agent behavior or residual backend
state from affecting subsequent evaluations.
\begin{table}[t]
\centering
\setlength{\tabcolsep}{4pt}
\begin{tabular}{l*{8}{c}}
\toprule
 & \multicolumn{4}{c}{Stock Trading} & \multicolumn{4}{c}{Auction} \\
\cmidrule(lr){2-5}\cmidrule(lr){6-9}
Task type & C & U & U+T & All & C & U & U+T & All \\
\midrule
Type-1    & 96.7\% & 85.0\% & 96.7\% & 92.8\% & 56.2\% & 59.4\% & 59.4\% & 58.3\% \\
Type-2    & 0.5\% & 1.8\% & 1.4\% & 1.2\% & 13.4\% & 14.3\% & 19.6\% & 15.8\% \\
Type-3    & 0.7\% & 1.5\% & 4.4\% & 2.2\% & 0.0\% & 0.8\% & 8.6\% & 3.1\% \\
Type-4    & 15.6\% & 15.6\% & 17.2\% & 16.1\% & 2.3\% & 4.7\% & 8.6\% & 5.2\% \\
\midrule
All types & 14.7\% & 14.2\% & 16.4\% & 15.1\% & 9.0\% & 10.5\% & 15.8\% & 11.8\% \\
\midrule
\addlinespace[4pt]
 & \multicolumn{4}{c}{Ride-hailing} & \multicolumn{4}{c}{Map} \\
\cmidrule(lr){2-5}\cmidrule(lr){6-9}
Task type & C & U & U+T & All & C & U & U+T & All \\
\midrule
Type-1    & 91.7\% & 89.6\% & 83.3\% & 88.2\% & 40.7\% & 37.0\% & 34.3\% & 37.3\% \\
Type-2    & 50.0\% & 69.8\% & 63.5\% & 61.1\% & 10.9\% & 10.9\% & 7.6\% & 9.8\% \\
Type-3    & 2.1\% & 2.1\% & 1.4\% & 1.9\% & 23.1\% & 19.2\% & 14.1\% & 18.8\% \\
Type-4    & 1.0\% & 2.1\% & 8.9\% & 4.0\% & 1.5\% & 2.3\% & 3.4\% & 2.4\% \\
\midrule
All types & 20.2\% & 24.4\% & 25.0\% & 23.2\% & 15.2\% & 13.9\% & 12.1\% & 13.7\% \\
\midrule
\addlinespace[4pt]
 & \multicolumn{4}{c}{Social Media} & \multicolumn{4}{c}{Video} \\
\cmidrule(lr){2-5}\cmidrule(lr){6-9}
Task type & C & U & U+T & All & C & U & U+T & All \\
\midrule
Type-1    & 50.0\% & 56.2\% & 50.0\% & 52.1\% & 73.3\% & 65.0\% & 75.0\% & 71.1\% \\
Type-2    & 19.4\% & 18.8\% & 24.3\% & 20.8\% & 1.4\% & 1.4\% & 1.4\% & 1.4\% \\
Type-3    & 13.9\% & 16.0\% & 19.4\% & 16.4\% & 29.2\% & 27.1\% & 26.0\% & 27.4\% \\
Type-4    & 9.4\% & 8.3\% & 13.0\% & 10.2\% & 3.8\% & 3.0\% & 5.3\% & 4.0\% \\
\midrule
All types & 17.0\% & 17.6\% & 21.2\% & 18.6\% & 21.7\% & 19.4\% & 21.7\% & 20.9\% \\
\midrule
\addlinespace[4pt]
 & \multicolumn{4}{c}{Cross-website} & \multicolumn{4}{c}{Total} \\
\cmidrule(lr){2-5}\cmidrule(lr){6-9}
Task type & C & U & U+T & All & C & U & U+T & All \\
\midrule
Type-1    & 15.6\% & 12.5\% & 12.5\% & 13.5\% & 61.1\% & 57.5\% & 58.5\% & 59.0\% \\
Type-2    & 18.8\% & 15.6\% & 12.5\% & 15.6\% & 14.2\% & 16.9\% & 17.3\% & 16.1\% \\
Type-3    & 6.2\% & 4.7\% & 6.2\% & 5.7\% & 10.6\% & 10.1\% & 11.3\% & 10.7\% \\
Type-4    & 7.8\% & 3.1\% & 4.7\% & 5.2\% & 5.2\% & 5.3\% & 8.5\% & 6.3\% \\
\midrule
All types & 10.4\% & 7.3\% & 7.8\% & 8.5\% & 15.8\% & 16.0\% & 17.7\% & 16.5\% \\
\bottomrule
\end{tabular}
\caption{Overview of success rate by temporal-constraint type, aggregated over four models. C: capped; U: uncapped; U+T: uncapped with automatic time information; All: pooled over the three configurations shown.}
\label{tab:agent-type}
\end{table}

\subsection{Clock Configuration}
\label{sec:clock-config}

For environments with time-evolving behavior, we use controllable simulated
clocks to drive temporal backend updates.
At the beginning of each task, the environment clock is initialized to a
predefined time anchor and subsequently advances throughout agent interaction.
Different applications use clock configurations appropriate to their domains,
such as market hours for stock trading and local time for ride-hailing.
Dynamic quantities, including ride estimates, stock prices, auction progress,
recommendation recency, and traffic-adjusted ETAs, depend on the current
environment time together with deterministic or seeded environment logic.
This design allows website state to continue evolving independently of agent
actions while keeping temporal evolution reproducible across runs.

\subsection{Agent and Temporal Interface}
\label{sec:agent-interface}

We use \texttt{browser-use} v0.12.1 as the common browser-agent scaffold and
retain its default reasoning-enabled system prompt, adding only a single
instruction that points the agent to a clock tool: ``Use
\texttt{get\_website\_time()} when the task depends on current website time.''
Agents use the default multimodal interface, receiving the current browser
state and screenshot at each step and interacting with the website through a
structured tool interface.
Up to five actions may be generated per step.
The system prompt otherwise includes no specialized guidance for deadlines,
temporal monitoring, or the semantics of the simulated clock.

In all configurations, \texttt{get\_website\_time()} is registered as a tool
that returns the current website time, the elapsed time since the task began,
and the duration of the previous agent step.
With automatic time information, the same fields are additionally included in
every step's \texttt{step\_info}, so the agent receives them without calling
the tool; without it, the agent obtains them only by calling the tool.
Agents can also invoke an explicit \texttt{wait(seconds)} action to allow time
to pass intentionally.
During a wait, the website and its backend state continue to evolve, and the
agent receives an updated browser observation at the next step.

\subsection{Human Evaluation Protocol}
\label{sec:human-protocol}

To assess the solvability of \projectname{} tasks and provide a human reference
for agent performance, we recruited 6 participants with backgrounds in computer
science or related technical fields and prior experience with modern web
applications.
For applications involving more specialized interaction patterns, such as stock
trading and map navigation, participants were familiarized with the basic
functionality of the corresponding website before evaluation.
This reduces failures caused primarily by unfamiliarity with the interface or
application domain rather than by the task itself.

We evaluated humans on all 781 tasks, spanning all six websites and the cross-website set.
Participants received the same natural-language task instructions as the
browser agents and interacted with the same self-hosted environments through a
standard browser interface.
Human participants could observe the website clock presented in the interface
and could wait naturally when a task required monitoring a changing state or
acting within a specified time window.
Human trajectories were evaluated using the same programmatic task evaluators
used for agent evaluation, ensuring a consistent success criterion.
\subsection{Compute Resources}
\label{sec:compute}
All \projectname{} websites and their backend services are containerized and
hosted on a single machine with an Intel Xeon Platinum 8253 CPU
(2.20\,GHz), 1.5\,TB of RAM, and 2\,TB of local storage.
No GPU is required to host the benchmark environments.
Agent inference is performed through hosted model APIs and therefore does not
require local accelerator resources.
Across all baseline rollouts reported in this paper, including the
capped/uncapped wait and temporal-information experiments, the total API usage
is approximately $2 \times 10^{9}$ tokens.

\section{Additional Results}
\label{sec:additional-analysis}
This section reports results that complement the main text: agent success broken down by temporal-constraint type (\Cref{sec:agent-results-by-task-type}) and a trajectory-level error analysis (\Cref{sec:error-analysis}).
\subsection{Success Rate by Temporal-Constraint Type}
\label{sec:agent-results-by-task-type}
We report the same four models under three configurations.
C denotes capped waits without automatic time information, U denotes uncapped
waits without automatic time information, and U+T denotes uncapped waits with
automatic time information; the All column pools these three configurations.
\Cref{tab:agent-type} summarizes success rates by temporal-constraint type
for each website.
\subsection{Error Analysis}
\label{sec:error-analysis}

To better understand where current browser agents fail in dynamic environments,
we manually inspect failed trajectories and assign each failure a primary cause.
When a trajectory violates multiple requirements, we attribute it to the
earliest failure that is most causally decisive for the final outcome.
Rather than constructing a fine-grained taxonomy for every task template, we
focus on recurring failure patterns that appear across different dynamic
applications.

\paragraph{Timing violations.}
The most prominent failure mode is the inability to reliably satisfy temporal
constraints.
Among the three environments covered by our detailed trajectory audit,
timing-related violations account for 60.9\% of Auction failures, 86.4\% of
Ride-hailing failures, and 52.2\% of Arenagram failures.
These failures include missing deadlines, acting before or after a required
window, and violating timing constraints within multi-stage interaction
sequences.
In many such cases, the agent identifies the correct target and attempts the
correct type of action, but executes it at the wrong time.
This pattern is particularly common in tasks that require the agent to first
observe a dynamic state, wait for the environment to evolve, and then react
within a limited window.

\paragraph{Dynamic-state tracking and re-decision.}
A second recurring failure mode is insufficient adaptation to state changes
that occur after an initial observation.
For example, in Auction, 21.7\% of failures arise because the agent continues
using a stale shortlist or target after bid activity or rankings have changed.
The agent may correctly identify a candidate early in the trajectory but fail
to recompute the decision immediately before acting.
A related pattern appears in Arenagram, where 26.1\% of failures involve the
recommendation or exploration loop: agents terminate before the recommendation
state reaches the requested target, or fail to verify the updated feed after
their interactions.

\paragraph{Interaction and completion errors.}
We also observe more conventional browser-agent failures, including incomplete
filtering or comparison, missing required mutations, selecting the wrong target,
and returning an answer that does not match the final website state.
These errors remain important, but they are less dominant in the audited
time-sensitive tasks.
For example, most Ride-hailing failures arise from violations in the timed
interaction chain rather than from basic route or vehicle recognition, while
only a small fraction of Auction failures are caused by incomplete shortlists
or missing observations.

\end{document}